\documentclass[conference]{IEEEtran}

\usepackage{amsmath,amssymb,amsfonts}

\usepackage{amsthm}
\usepackage{mathtools}
\usepackage{bm}
\usepackage{times}
\usepackage[utf8]{inputenc}
\usepackage[T1]{fontenc}
\usepackage{textcomp}
\usepackage[numbers,sort&compress]{natbib}
\usepackage[bookmarks=true]{hyperref}
\usepackage{cleveref}
\usepackage{balance}
\usepackage{algorithm}
\usepackage{algpseudocode}
\crefname{algorithm}{Algorithm}{Algorithms}

\hypersetup{
    colorlinks=false,
    citebordercolor={0 1 0},
    pdfborder={0 0 1},
    pdftitle={Safe Humanoid Whole-Body Control},
    pdfauthor={},
    pdfsubject={Humanoid control with safety constraints},
    pdfkeywords={Humanoid control, deterministic constrained optimal control, epigraph form}
}

\newtheorem{problem}{Problem}

\newtheorem{definition}{Definition}

\newtheorem{remark}{Remark}

\newcommand{\X}{\mathcal{X}}
\newcommand{\U}{\mathcal{U}}
\newcommand{\C}{\mathcal{C}}

\newcommand{\R}{\mathbb{R}}

\newcommand{\B}{\mathcal{B}}

\usepackage{xcolor}
\usepackage{tikz}
\usetikzlibrary{arrows.meta,positioning,fit,calc}
\usepackage{afterpage}
\usepackage{wrapfig}
\newif\ifanonymous
\anonymousfalse 
\usepackage{xspace}
\usepackage{booktabs}
\usepackage{multirow}
\usepackage{float}


\definecolor{berkeleyblue}{HTML}{003262}
\definecolor{magentaPink}{HTML}{C94F9D} 

\begin{document}

\newcommand{\method}{{SuperSafe}\xspace}

\title{\method: Safe Humanoid Whole-Body Control via Constrained Reinforcement Learning 
}
\ifanonymous
\author{Author Names Omitted for Anonymous Review}
\else
\author{
    \IEEEauthorblockN{Sangli Teng$^{\dagger}$, Huixuan Cheng$^{\dagger}$, Andy Yat Ho Liu, Qiayuan Liao, Koushil Sreenath}
    \IEEEauthorblockA{
        \texttt{\{sangliteng, huixuan\_cheng, andyliu29, qiayuanl, koushils\}@berkeley.edu}\\
        $^{\dagger}$Equal contribution.
    }
}
\fi
\makeatletter
\let\@oldmaketitle\@maketitle
\renewcommand{\@maketitle}{\@oldmaketitle
  \begin{center}
    \includegraphics[width=\textwidth]{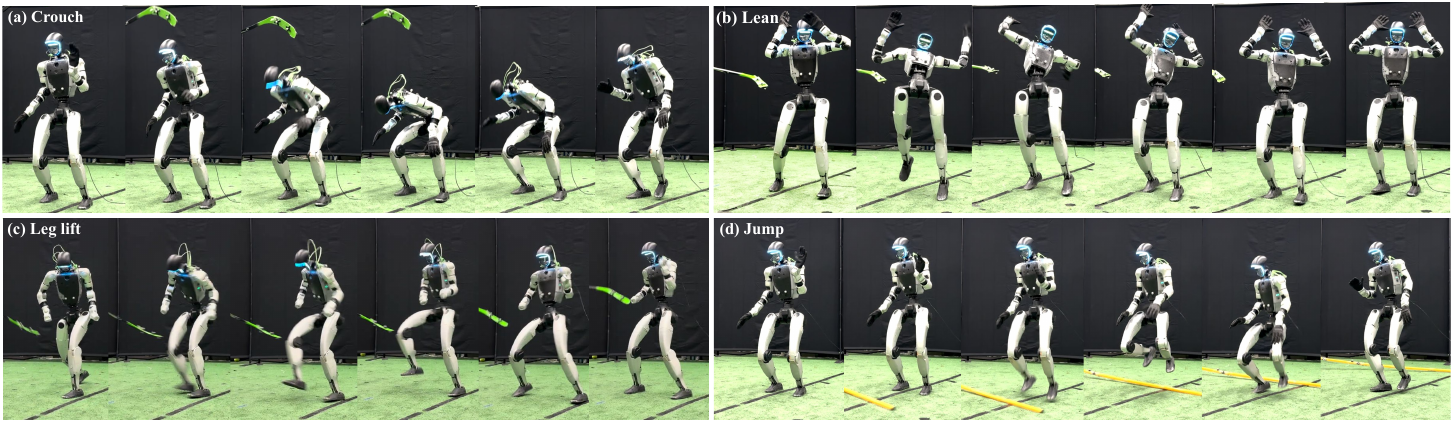}
  \end{center}
  \vspace{-2mm}
  {\footnotesize\setcounter{figure}{0}\refstepcounter{figure}\label{fig:teaser}Fig.~\thefigure.\hspace{0.5em}\textbf{Real-world experiment of \method.} We train a single safe tracking policy to enable a humanoid robot to track all 40 clips of human motions in the LAFAN1 dataset while avoiding dynamic obstacles. We show that the robot learns to (a) crouch when the obstacle attacks the head, (b) lean away when the obstacle attacks the waist, (c) lift its leg when the obstacle attacks the leg, and (d) jump when a stick sweeps on the ground while mimicking human dancing under different safety specifications. These dodging motions emerge from constraints and are not part of the motion dataset. 
  \par}
  \vspace{3mm}}
\makeatother

\maketitle
\thispagestyle{empty}
\pagestyle{empty}

\begin{abstract}
    General and expressive humanoid whole-body control requires tracking diverse human motions while maintaining safety in the physical world. 
    In this work, we present \method, a whole-body humanoid control framework that jointly synthesizes a safe tracking policy and its candidate forward invariant set as the safety certificate. \method formulates humanoid motion tracking as a safety-constrained optimal control problem and solves its epigraph form via bilevel optimization.
    In the inner problem, we learn a budget-conditioned tracking policy through a differentiable world model. The budget specifies how much tracking performance may be sacrificed to ensure safety. 
    In the outer problem, we search for the optimal budget.
    Our experiments show that the proposed method enables a \emph{single} policy to track highly agile human motions on a physical humanoid robot while maintaining safety in dynamic environments. The demos are at \href{https://supersafe-humanoid.github.io/}{\textcolor{magentaPink}{supersafe-humanoid.github.io}}.
\end{abstract}

\section{Introduction}
\label{sec:introduction}
\begin{table*}[t]
    \centering
    \caption{Comparison of existing safe learning methods and applications on humanoids.
    }
    \label{tab:method-comparison}
    \begin{tabular*}{\textwidth}{@{\extracolsep{\fill}}lcccccc@{}}
        \hline
        & \textbf{SuperSafe}
        & SuperMimic~\cite{liao2026supermimic}
        & EFPPO~\cite{so2023solving}
        & PPO~\cite{schulman2017proximal, liao2026beyondmimic}
        & Constrained RL~\cite{stooke2020responsive, yu2022reachability}
        & Safety Filter~\cite{yang2026pacman, qu2026ressafe, morton2026constrained}
        \\
        \hline
        Scalability$^{a}$       & $\checkmark$ & $\checkmark$ & $\times$     & $\times$     & $\times$ & $\times$\\
        Training stability$^{b}$ & $\checkmark$ & $\checkmark$ & $\checkmark$ & $\checkmark$ & $\times$ & $\checkmark$\\
        Certifiability$^{c}$     & $\checkmark$ & $\times$     & $\checkmark$ & $\times$  & $\checkmark$ & $\scalebox{0.8}{$\bigcirc$}^{d}$\\
        \hline
    \end{tabular*}
    \par\smallskip
    \parbox{\textwidth}{
        $^{a}$Capable of training a single policy for diverse human motions.
        $^{b}$Capable of avoiding  numerical issues due to large multipliers or penalties.
        $^{c}$Capable of obtaining an explicit representation of a forward invariant safe set.
        $^{d}$Certifiable by assuming a valid barrier certificate exists.
        }
\end{table*}

Humanoid robots are expected to operate in spaces shared with people.
Agility and versatility matter only when the robot can act safely around them; a capable but unsafe robot cannot be meaningfully deployed.
The recent humanoid motion tracking paradigm~\cite{peng2018deepmimic,liao2026beyondmimic,liao2026supermimic} provides this versatility by translating reference motion into dynamically feasible actions.
\textbf{However, a fundamental gap remains between reproducing human motion and executing it safely in the physical world.}

Recent work on general-purpose motion tracking uses large collections of human motion capture data to train a single humanoid policy to reproduce movements ranging from everyday locomotion to dance and athletic skills~\cite{chen2025gmt,sonic,qi2026humanoidgpt}.
A common training objective rewards fidelity to the reference motion without explicitly enforcing safety constraints~\cite{peng2018deepmimic,liao2026beyondmimic,liao2026supermimic}.
When the reference brings the robot too close to an obstacle, avoiding a collision requires a coordinated whole-body deviation from the demonstrated motion.

Safety-critical learning methods can incorporate reachability constraints during policy training~\cite{yu2022reachability,so2023solving} or use a safety filter to modify the nominal action when a constraint violation is predicted~\cite{fisac2019general,hsu2024safetyfilter}.
Recent work solves constrained optimization at runtime in humanoid motion tracking~\cite{morton2026constrained} to filter unsafe motions at both the kinematic and dynamic levels.
However, projecting the optimal actions from unconstrained RL by a safety filter does not guarantee that the projected actions are optimal.
Switching to a recovery policy can also interrupt the tracking policy~\cite{he2024agile} to ensure safety at the cost of the optimality of the closed-loop systems. 
A key research gap is the lack of principled approaches to integrating safety into whole-body motion tracking while preserving the optimality. 


We therefore propose the~\method framework that jointly synthesizes a safe whole-body tracking policy together with its candidate forward invariant set as a safety certificate.
To learn the policy and safety certificate, we formulate the safe motion tracking as a constrained optimal control problem and solve its epigraph formulation~\cite{so2023solving} with backpropagation through a learned world model~\cite{liao2026supermimic}.
Our contributions are: 
\begin{enumerate}
    \item We formulate safe humanoid control as a constrained optimal control problem that minimizes the motion tracking cost while subject to the safety constraints.  
    \item We propose \method, an Epigraph-Form Backpropagation Through Time (EF-BPTT) 
    algorithm that uses a learned world model to train a safe tracking policy and learn its candidate forward invariant safe set.  
    \item We provide experimental validation of agile human-motion tracking while achieving whole-body safety in dynamic environments.  
\end{enumerate}




\begin{figure*}[t]
\centering
\includegraphics[width=\textwidth]{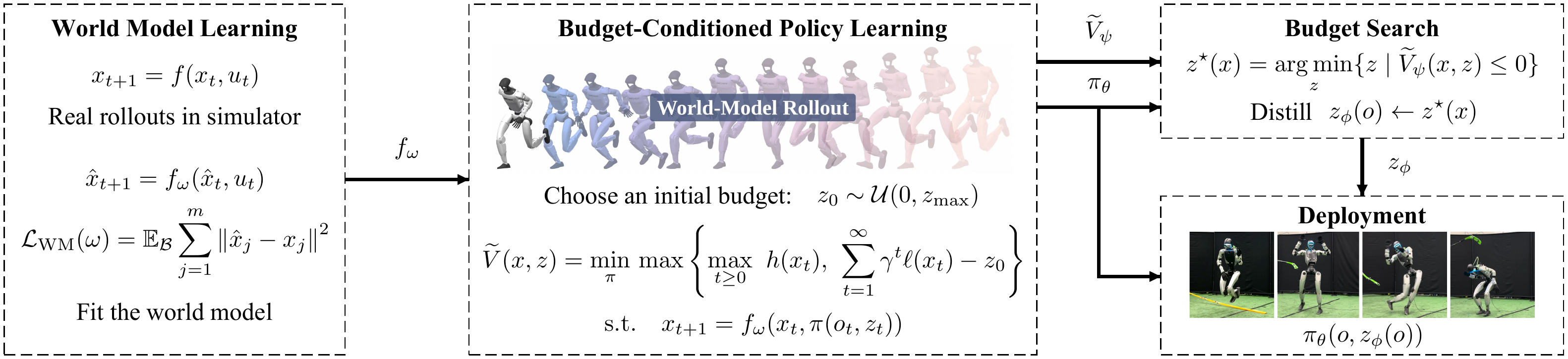}
\caption{\textbf{Overview of \method.} A world model is learned from simulation rollouts to assist in solving the epigraph-form constrained optimal control problem. An initial budget $z_0$ is chosen to train a budget-conditioned policy. Then the optimal budget is extracted from the value function and distilled for deployment. 
}
\label{fig:method}
\end{figure*}

\section{Related Work}
\label{sec:related-work}

\subsection{Safety-Critical Control}
Control Barrier Functions (CBFs) encode forward invariance of a known safe set as input constraints that can be combined with performance objectives in a quadratic program~\cite{ames2017cbf}. Their discrete-time variant~\citep{agrawal2017discrete} extends the forward invariance to discrete systems such as locomotion to decide the safe foot placement. 
Hamilton--Jacobi (HJ) reachability instead characterizes safe regions through value functions of optimal-control or differential-game problems~\cite{bansal2017hj}.
Control barrier-value functions~\cite{choi2021cbvf} connect reachability-based guarantees to online quadratic-program control.
For complex dynamics and high degree-of-freedom systems, constructing a valid barrier remains difficult, and grid-based HJ computation scales exponentially with the state dimension~\cite{choi2021cbvf,bansal2017hj}.

\subsection{Learning Safety Certificates}
Control certificates characterize properties such as stability, set invariance, and convergence to a reference trajectory.
For polynomial dynamics, sum-of-squares programs can synthesize stabilizing feedback together with a Lyapunov function~\cite{prajna2004nonlinear}, while occupation-measure relaxations~\cite{lasserre2008nonlinear} can synthesize feedback and approximate finite-horizon backward reachable sets~\cite{majumdar2014occupation}.
Neural approaches learn control Lyapunov functions for stabilization~\cite{chang2019neural}, control barrier functions from safe demonstrations~\cite{robey2020learning}, and control contraction metrics for trajectory tracking~\cite{sun2021contraction}.
Dai et al.~\cite{dai2021lyapunov} jointly learn a controller and a Lyapunov function and verify the decrease condition by mixed-integer programming; Yang et al.~\cite{yang2024lyapunov} use branch-and-bound verification to certify learned controllers under both state and output feedback.
For safety, robust neural Lyapunov-barrier functions combine stability and invariance conditions under model uncertainty~\cite{dawson2022robust}, while scenario optimization and conformal prediction provide probabilistic guarantees for learned reachable tubes~\cite{lin2024verification}.
Such safety certificates can guide interventions when a nominal policy risks leaving the safe set.

When a safety certificate is available, a safety filter can then check each nominal action against a safe set and pass it through or replace it with a safe correction or backup action~\cite{hsu2024safetyfilter}.
HJ reachability yields uncertainty-aware interventions that minimally alter the nominal action~\cite{fisac2019general}, while DeepReach~\cite{bansal2021deepreach} approximates higher-dimensional HJ values with a neural PDE solver.
Gameplay Filters~\cite{nguyen2024gameplay} test candidate actions against adversarial simulated futures and replace unsafe proposals with a learned safety policy.
ResSafe~\cite{qu2026ressafe} learns residual corrections to a humanoid nominal policy as an implicit filter.

\subsection{Legged Robot Control}
GMT~\cite{chen2025gmt} combines adaptive motion sampling with a mixture-of-experts policy to track diverse whole-body motions with a single humanoid controller. 
BeyondMimic~\cite{liao2026beyondmimic} combines motion tracking with guided diffusion to generate whole-body behaviors that satisfy different task objectives.
SONIC~\cite{sonic} scales motion capture data, model capacity, and training compute to learn a general-purpose controller that tracks previously unseen motions. 
Humanoid-GPT~\cite{qi2026humanoidgpt} pretrains a causal Transformer on two billion frames of retargeted human motion for zero-shot tracking of new reference motions. 
SuperMimic~\cite{liao2026supermimic} learns a differentiable world model of humanoid dynamics and trains a whole-body tracking policy via backpropagation through time (BPTT).

For safety-critical legged control, discrete-time CBFs~\cite{agrawal2017discrete} address bipedal navigation among moving obstacles, and HJ reachability with hybrid state resets yields regions of attraction and stabilizing controllers for walking robots~\cite{choi2022hybrid}.
CaT~\cite{chanesane2024cat} incorporates constraints into locomotion policy training by using the magnitude of each violation to determine the probability of termination.
Agile But Safe~\cite{he2024agile} uses a learned reach-avoid value network to switch between agile and recovery policies for collision-free quadrupedal locomotion.
For humanoid emergency stopping, Safe-Stop~\cite{long2026safestop} learns to estimate whether the robot can reach a stable halt and uses this estimate to select between a stopping policy and a damping fallback.
More recently, CBF-RL~\cite{yang2026cbfrl} incorporates barrier-based action filtering into policy training and demonstrates humanoid obstacle avoidance without a runtime filter.
PAC-MAN~\cite{yang2026pacman} incorporates whole-body CBF in the reward for RL training. 
Click and Traverse~\cite{xue2026collisionfree} uses a whole-body potential field to train humanoids to navigate cluttered indoor scenes.
BARE~\cite{li2026bare} selects evasive motions from a library of human demonstrations according to the threatened body region and adjusts their timing as an obstacle approaches.
ConstrainedMimic~\cite{morton2026constrained} enforces safety by applying kinematic and dynamic CBF-QPs to a pre-trained policy.
A more recent method for safe whole-body tracking~\cite{morton2026safetracking} relies on penalty-based rewards and episode termination, and considers only stationary obstacles, not obstacles moving toward the robot. 
Going beyond these approaches, our method learns a safe tracking policy that responds promptly to dynamic obstacles, producing diverse dodging behaviors.

The constrained RL methods, instead, synthesize the safety certificate and safe policy at the same time~\cite{yu2022reachability, stooke2020responsive}. To improve stability by avoiding large multipliers or penalties, EFPPO~\cite{so2023solving} proposes to solve the epigraph form of the constrained optimization in the model-free RL framework.

We summarize the existing methods in~\Cref{tab:method-comparison}. In this work, we use model-based reinforcement learning (MBRL) to train a high-performance humanoid motion tracking policy while explicitly learning a certifiable safe set. The resulting policy scales to a large and diverse set of reference motions while exhibiting various evasive maneuvers.


\section{Preliminaries}
\label{sec:prelim}

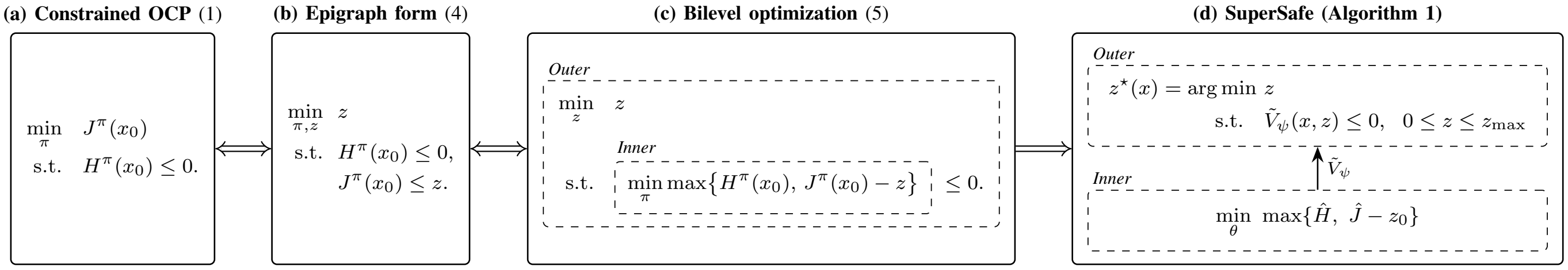
\begin{figure*}[t]
\centering
\resizebox{\textwidth}{!}{
\begin{tikzpicture}[
  font=\footnotesize,
  >={Stealth[length=2.2mm]},
  frame/.style={draw, rounded corners=2pt, line width=0.6pt, inner sep=5pt},
  sub/.style={draw, dashed, rounded corners=2pt, inner sep=3pt, align=center},
  body/.style={align=center, inner sep=0pt},
  ttl/.style={font=\footnotesize\bfseries, anchor=south},
  tag/.style={font=\scriptsize\itshape, anchor=north west, inner sep=2pt},
  lab/.style={font=\scriptsize, align=center},
  flow/.style={->, line width=0.6pt},
]
\node[sub, minimum width=6.4cm, inner xsep=6pt, inner ysep=5pt, anchor=north west] (Ro) at (0,0) {%
  $\begin{aligned}
   z^\star(x) = \arg \min\ & z \\
   \mathrm{s.t.}\quad & \tilde V_\psi(x,z)\leq 0,\ \ 0 \le z \le z_{\max}
  \end{aligned}$};
\node[sub, minimum width=6.4cm, inner xsep=6pt, inner ysep=5pt, anchor=north west] (Ri) at ($(Ro.south west)+(0,-0.6cm)$) {%
  $\displaystyle \min_\theta\ \max\{\hat H,~\hat J-z_0\}$};
\node[tag, anchor=south west] (RoT) at (Ro.north west) {Outer};
\node[tag, anchor=south west] (RiT) at (Ri.north west) {Inner};
\path let \p1=(RoT.north), \p2=(Ri.south) in coordinate (dmid) at (0,{(\y1+\y2)/2});

\node[sub, anchor=east, inner xsep=6pt, inner ysep=5pt] (Bo) at ($(Ro.west|-dmid)+(-0.8cm-12pt,-0.1cm)$) {%
  $\begin{aligned}
   \min_{z} \quad & z \\[3pt]
   \mathrm{s.t.}\quad & \tikz[baseline=(bi.base)]\node[sub, inner xsep=5pt, inner ysep=4pt,
        label={[tag, anchor=south west, inner sep=1pt, yshift=2pt]north west:Inner}] (bi)
        {$\displaystyle\min_\pi \max\bigl\{H^\pi(x_0),\,J^\pi(x_0)-z\bigr\}$}; \ \leq 0.
  \end{aligned}$};
\node[tag, anchor=south west] (BoT) at (Bo.north west) {Outer};

\path let \p1=(BoT.north), \p2=(RoT.north) in coordinate (top) at (0,{max(\y1,\y2)+0.12cm});
\path let \p1=(Bo.south), \p2=(Ri.south) in coordinate (bot) at (0,{min(\y1,\y2)-0.18cm});
\path let \p1=(top), \p2=(bot) in coordinate (mid) at (0,{(\y1+\y2)/2});

\node[frame, fit=(Bo)(Bo.west|-top)(Bo.west|-bot), inner sep=6pt, inner ysep=0pt] (Bf) {};
\node[frame, fit=(Ro)(Ri)(Ro.west|-top)(Ro.west|-bot), inner sep=6pt, inner ysep=0pt] (Rf) {};
\node[body, anchor=east] (E) at ($(Bf.west|-mid)+(-0.8cm-6pt,0)$) {%
  $\begin{aligned}
   \min_{\pi,z}\ \ & z \\
   \mathrm{s.t.}\ \ & H^\pi(x_0)\leq 0, \\
                    & J^\pi(x_0)\leq z.
  \end{aligned}$};

\node[body, anchor=east] (P) at ($(E.west)+(-0.8cm-12pt,0)$) {%
  $\begin{aligned}
   \min_{\pi}\quad & J^\pi(x_0)\\
   \mathrm{s.t.}\quad & H^\pi(x_0)\leq 0.
  \end{aligned}$};

\node[frame, fit=(P)(P|-top)(P|-bot), inner sep=6pt, inner ysep=0pt] (Pf) {};
\node[frame, fit=(E)(E|-top)(E|-bot), inner sep=6pt, inner ysep=0pt] (Ef) {};

\node[ttl] at (Pf.north) {(a) Constrained OCP \eqref{eq:constrained-ocp}};
\node[ttl] at (Ef.north) {(b) Epigraph form \eqref{eq:epigraph-policy}};
\node[ttl] at (Bf.north) {(c) Bilevel optimization \eqref{eq:epigraph-bilevel}};
\node[ttl] at (Rf.north) {(d) \method (\Cref{alg:learning})};

\draw[double, double distance=1.6pt, line width=0.5pt, {Implies}-{Implies}] (Pf.east) -- (Ef.west);
\draw[double, double distance=1.6pt, line width=0.5pt, {Implies}-{Implies}] (Ef.east) -- (Ef.east-|Bf.west);
\draw[double, double distance=1.6pt, line width=0.5pt, -{Implies}] (Bf.east) -- (Bf.east-|Rf.west);

\draw[flow] (Ro.south|-Ri.north) -- node[lab, right]{$\tilde V_\psi$} (Ro.south);
\end{tikzpicture}}
\caption{\textbf{From constrained optimal control to \method.} Problems (a), (b) and (c) are equivalent. \method in (d) solves the inner problem with model-based reinforcement learning and searches for the optimal budget in the outer problem using the learned critics.
}
\label{fig:ef-pipeline}
\end{figure*}

\subsection{Constrained Optimal Control}
Consider a discrete-time system with state $x_t\in\X$, control input $u_t\in\U$, and dynamics $f:\X\times\U\rightarrow\X$.
Given an initial state $x_{\mathrm{init}}$, nonnegative stage cost $\ell:\X\times\U\rightarrow\R_{\geq 0}$, and scalar safety constraint $h:\X\rightarrow\R$, we consider the discounted infinite-horizon constrained optimal control problem:
\begin{equation}
\label{eq:constrained-ocp}
    \begin{aligned}
\min_{\pi}\quad
            & \sum_{t=0}^{\infty}\gamma^t\ell(x_t,\pi(x_t))\\
        \mathrm{s.t.}\quad
            & x_{t+1}=f(x_t,\pi(x_t)),\\
            &h(x_t)\leq 0, \\
            & x_0=x_{\mathrm{init}}. 
    \end{aligned}
\end{equation}
where $\gamma\in(0,1)$ is the discount factor and $\pi:\X\rightarrow\U$ is a feedback policy. For a fixed $\pi$, denote its cost by $J^\pi(x_0)=\sum_{t=0}^{\infty}\gamma^t\ell(x_t,\pi(x_t))$ and its maximum constraint value by $H^\pi(x_0)=\sup_{t\geq 0}h(x_t)$.
Then we have the equivalence by $h(x_t)\leq 0\ \ \forall t\geq 0
    \ \Longleftrightarrow\ H^\pi(x_0)\leq 0$.
Positive $h$ indicates a safety violation, so \eqref{eq:constrained-ocp} imposes the constraint at every time step.
For brevity, we henceforth write $\ell_t=\ell(x_t,\pi(x_t))$. 

\subsection{Safety and Forward Invariance}
\label{sec:prelim-safety}
We define safety through forward invariance~\cite{ames2017cbf}.
Let $\mathcal S=\{x\in\X:h(x)\leq 0\}$ denote the constraint-admissible set.
\begin{definition}[Forward Invariance]
\label{def:invariant}
    A set $\C$ is forward invariant under $\pi$ if every closed-loop trajectory initialized in $\C$ remains in $\C$ for all $t\geq 0$.
    For the discrete-time dynamics in \eqref{eq:constrained-ocp}, this is equivalent to
    \begin{equation}
    \label{eq:prelim-invariance}
        f(x,\pi(x))\in\C,\qquad\forall x\in\C.
    \end{equation}
\end{definition}
Moreover, we say a forward invariant set $\C$  conditioned on $\pi$ is safe if $\C \subseteq \mathcal S$, and thus every trajectory starting in $\C$ satisfies $h(x_t)\leq 0$ for all $t\geq 0$.

\begin{remark}
    The {forward invariant} set $\C$ may be a strict subset of $\mathcal S$, and a nonempty $\C$ need not exist under $\pi$.
    Evaluating $h(x)$ checks membership in $\mathcal S$, but finding an invariant $\C$ requires accounting for future closed-loop states. 
\end{remark}

\subsection{Epigraph Form Reformulation}
We solve~\eqref{eq:constrained-ocp} by constrained reinforcement learning. A standard way to solve~\eqref{eq:constrained-ocp} is to search for the saddle point of its Lagrangian form:
\begin{equation}
\label{eq:lag-ocp}
\begin{aligned}
 \max_{\mu}\min_\pi \ &J^\pi(x_0) + \mu H^\pi(x_0)\\
    \mathrm{s.t.}\ &H^\pi(x_0) \le 0, ~\mu \ge 0, ~H^\pi(x_0) \mu = 0.
\end{aligned}
\end{equation}
As the Lagrangian form~\eqref{eq:lag-ocp} has infinitely large multipliers at infeasible states that can be sampled during training, we instead consider its epigraph form reformulation~\citep{boyd2004convex, so2023solving} for stable training. 

An auxiliary variable $z\in\R$ is then introduced to bound the policy cost from above to yield the epigraph form of \eqref{eq:constrained-ocp}:
\begin{equation}
\label{eq:epigraph-policy}
    \begin{aligned}
        \min_{\pi,z}\ \ &z \\  
        \mathrm{s.t.}\ \ &H^\pi(x_0)\leq 0, \\
                         &J^\pi(x_0)\leq z.
    \end{aligned}
\end{equation}
For a feasible policy, the smallest admissible $z$ equals $J^\pi(x_0)$, so minimizing over policies recovers the constrained optimal cost. As $H^\pi(x_0) \le 0 $ and $J^\pi(x_0) \le z \Leftrightarrow \max\{H^\pi(x_0),~ J^\pi(x_0)-z\} \le 0$, we reformulate~\eqref{eq:epigraph-policy} via the following bilevel optimization:
\begin{subequations}
\label{eq:epigraph-bilevel}
\begin{align}
    \min_{z} \quad & z
    \label{eq:epigraph-bilevel-a}\\
    \mathrm{s.t.}\quad
    & \min_\pi \max\bigl\{H^\pi(x_0),\,J^\pi(x_0)-z\bigr\}\leq 0.
    \label{eq:epigraph-bilevel-b}
\end{align}
\end{subequations}
The equivalence between~\eqref{eq:epigraph-bilevel} and~\eqref{eq:epigraph-policy} is introduced in~\cite{so2023solving}. 
Define the inner objective as
\begin{equation}
\label{eq:epigraph-objective}
\tilde J^\pi(x_0,z)=\max~\{H^\pi(x_0),~J^\pi(x_0)-z\}.
\end{equation}
The inner problem \eqref{eq:epigraph-bilevel-b} optimizes over $\pi$ for a fixed budget $z$ and the outer problem \eqref{eq:epigraph-bilevel-a} finds the smallest $z$ that ensures $\min_\pi \tilde J^\pi(x_0, z) \le 0$. 
At the optimal policy $\pi^\star$, we have the solution $z^\star(x_0) = J^{\pi^\star}(x_0)$. The connections between these optimization problems are summarized in Fig.~\ref{fig:ef-pipeline}. 
\begin{remark}
\label{rmk:inf-z}
    Intuitively, as $z \rightarrow \infty$, the first term $H^\pi(x_0)$ 
    dominates $\tilde J^\pi$ to enable the inner optimization to focus on safety. When $z \rightarrow -\infty$, the second term $J^\pi(x_0) - z$ dominates to make \eqref{eq:epigraph-bilevel-b} minimize $J^\pi(x_0)$. For infeasible $x_0$, $H^\pi(x_0) > 0$ persists and no finite budget $z$ can make $H^\pi(x_0) \le 0$.
\end{remark}

\begin{remark}
    Under dual ascent on the Lagrangian form~\eqref{eq:lag-ocp}, persistent constraint violation at infeasible states increases $\mu$, amplifies constraint gradients, and can destabilize policy training~\cite{so2023solving}. In \eqref{eq:epigraph-objective}, $z$ instead shifts the cost branch without scaling those gradients. 
\end{remark}

\section{Problem Formulation}
\label{sec:formulation}

The main goal of this work is to train a safe humanoid whole-body control policy by solving~\eqref{eq:constrained-ocp}. Let $x_t$ be the robot configuration states, and let $e_t$ describe the environment, including obstacle geometry that specifies the safe sets.
The policy receives the observation $o_t=O(x_t,e_t)$
that maps robot and environment states to possibly proprioceptive and partial environment information.
With the tracking goal $g_t$ coming from a reference motion, the policy and robot dynamics are 
\begin{equation}
\label{eq:robot-dynamics}
    u_t=\pi_\theta(o_t,g_t)\ \text{and } x_{t+1}=f(x_t,u_t),
\end{equation}
where $\theta$ denotes the parameters to optimize. Safety depends on both the robot and its environment $    h(x_t,e_t)\leq 0,\
    \mathcal{S}(e)=\{x\in\X:h(x,e)\leq 0\}.$
Under policy $\pi$, the safety in the sense of forward invariance of the closed-loop dynamics requires the forward invariant set satisfy $\C\subseteq\mathcal S(e)$ and 
\begin{equation}
\label{eq:invariance}
    f(x,\pi_\theta(O(x,e),g))\in\C,
    \quad \forall x\in\C,
\end{equation}
for every reference and environment condition covered by the task, as in Definition~\ref{def:invariant}. Under this setting, we define: 
\begin{problem}[Safe Humanoid Whole-Body Control]
\label{prob:safe-tracking}
    Given a maximum tracking budget $z_{\max}$, jointly synthesize the policy $\pi_\theta$ and a set $\C$ such that, for every $x_0\in\C$, $J^{\pi_\theta}(x_0)\leq z_{\max}$, $h(x_t,e_t)\leq 0$ for all $t\geq 0$, and \eqref{eq:invariance} holds. 
\end{problem}
Jointly obtaining a policy $\pi_\theta$ and the associated forward invariant safe set $\mathcal{C}$ is particularly challenging for humanoids with high-dimensional whole-body dynamics.

\section{Main Algorithm}
\label{sec:method}


Now we introduce the main algorithm for learning the safe motion tracking policy and candidate safety certificate. The overview of \method is shown in Fig.~\ref{fig:method}. 
\subsection{Safe Humanoid Tracking}
\label{sec:tracking}
As in~\cite{liao2026beyondmimic,liao2026supermimic}, we employ the kernel-based tracking rewards
\begin{equation}
\label{eq:trk-reward}
    r^{\mathrm{trk}} = \sum_i w_i\exp(-\epsilon_i^2/\sigma_i^2).
\end{equation}
For link $i$, we have $\epsilon_i$ as the distance between the reference and actual state, $ \sigma_i$ as the kernel bandwidth, and $w_i$ as the weight. We write the corresponding stage cost as $\ell_t=r_{\max}-r^{\mathrm{trk}}_{t}$.

We encode safety with a scalar function $h(x,e)$, whose positive superlevel set $\{x:h(x,e)>0\}$ represents collision.
For example, consider a spherical robot-body envelope with center $p_b(x)$ and radius $\rho_b$, and a spherical obstacle with center $p_o(e)$ and radius $\rho_o$.
We define
\begin{equation}
\label{eq:obstacle-constraint}
    h(x,e)=\rho_b+\rho_o-\|p_b(x)-p_o(e)\|.
\end{equation}
For multiple body envelopes and obstacles, $h$ is the maximum of $h_i$ over all pairs, e.g., $h=\max\{h_1, h_2\}$ for two pairs of body-obstacle constraints. 

\begin{remark}
    Without reference motions, reachability-based safety filters may require computation over the entire state space~\cite{fisac2019general,bansal2021deepreach}.
    Motion tracking instead enables joint synthesis of the policy and candidate safety certificate within neighborhoods of reference trajectories.
\end{remark}

\subsection{Epigraph-Form Policy and Certificate Learning}
\label{sec:learning}
We adopt the bilevel structure of EFPPO~\cite{so2023solving} and optimize the inner problem by BPTT through a differentiable world model~\cite{liao2026supermimic}. For simplicity, we omit the explicit dependence of the policy $\pi$ and the critics on $e$ and $g$ in the notation that follows.
The EF-BPTT algorithm is summarized in \Cref{alg:learning} and consists of the following steps:

\afterpage{%
\begin{algorithm}[t]
    \caption{Epigraph-Form Backpropagation Through Time}
    \label{alg:learning}
    \begin{algorithmic}[1]
        \Require Maximum budget $z_{\max}$ and reference motions $g_t$.
        \Repeat \Comment{Inner Problem}
            \State Collect transition pairs using the current policy.
            \State Fit $ f_\omega$ with the $m$-step loss \eqref{eq:world-model-fit}.
            \State Sample $z_0\sim\mathrm{Uniform}(0,z_{\max})$ per rollout.
            \State Roll out $\pi_\theta$ with $f_\omega$ fixed and update $z_t$ by~\eqref{eq:x-z-dyn}.
            \State Compute $\hat J,\hat H$ using \eqref{eq:rollout-returns}.
            \State Update $\pi_\theta$ by BPTT on \eqref{eq:actor-loss}.
            \State Fit the tracking critic $V^\ell_\psi$ and safety critic $V^h_\psi$.
        \Until{policy training is complete}
        \State Fix the learned policy $\pi_\theta$ and critics $V_\psi^\ell$ and $ V_\psi^h$.
        \Repeat \Comment{Outer Problem}
            \State Compute $z^\star(x)$ by bisection in \eqref{eq:epigraph-control}.
            \State Distill $z_\phi(o)$ from $z^\star(x)$.
        \Until{budget training is complete}
        \State Deploy $\pi_\theta(o,z_\phi(o))$.
    \end{algorithmic}
\end{algorithm}
}

\subsubsection{Learning a World Model}
As in~\cite{liao2026supermimic}, the learned differentiable world model greatly accelerates the policy training. 
In this work, we fit the world model $f_\omega$ parameterized by $\omega$ on $m$-step windows from the replay buffer $\B$.
Starting at each logged state $\hat x_0=x_0$, the model rolls forward under logged actions and minimizes error between the predicted state $\hat x_j$ from the world model and true state $x_j$ from the environment through the following loss function: 
\begin{equation}
\label{eq:world-model-fit}
\mathcal{L}_{\mathrm{WM}}(\omega)
        =\mathbb{E}_{\mathcal{B}}\sum_{j=1}^{m}\|\hat x_j-x_j\|^2.
\end{equation}
\subsubsection{Budget-conditioned Tracking Policy Learning}
We sample an initial budget $z_0$ in the interval $z_0\in[0,z_{\max}]$. For each $z_0$, we optimize the policy through the imagined rollouts and update the remaining budget with $f_\omega$ frozen: 
\begin{equation}
\label{eq:x-z-dyn}
\begin{aligned}
    \hat x_{t+1}&= f_\omega\bigl(\hat x_t,\pi_\theta(\hat o_t,z_t)\bigr), \\
    \ z_{t+1}&=(z_t-\ell_t)/\gamma,    
\end{aligned}
\end{equation}
where $\hat o_t=O(\hat x_t,e_t)$. We consider two critics $V^\ell$ and $V^h$ to approximate the tracking and safety value functions, respectively, by minimizing the residuals of the following Bellman equations:
\begin{equation}
\label{eq:critic-recursions}
    \begin{aligned}
        V^\ell( x_t,z_t) &= \ell_t+\gamma V^\ell( x_{t+1},z_{t+1}),\\
        V^h( x_t,z_t) &= \max\{h( x_t),\ V^h( x_{t+1},z_{t+1})\}.
    \end{aligned}
\end{equation}
\begin{figure}[t]
    \centering
    \includegraphics[width=0.4\linewidth]{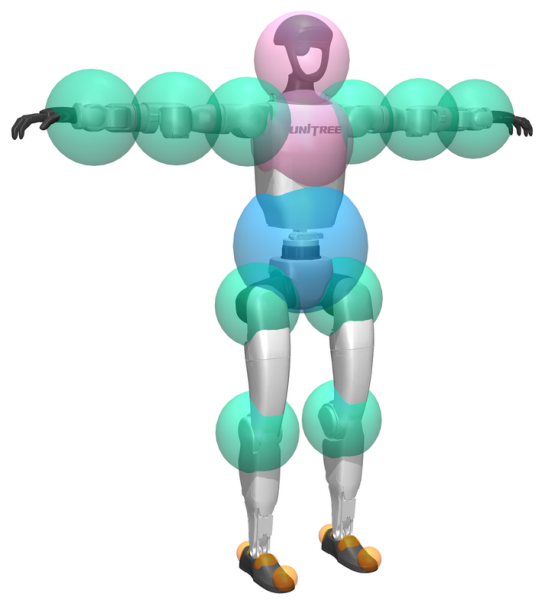}
  \caption{\textbf{Spherical safety constraints.} Constraints are formulated as spheres attached to the tracked bodies.}
    \label{fig:corridors}
\end{figure}
\begin{figure*}[t]
\centering
\includegraphics[width=\textwidth]{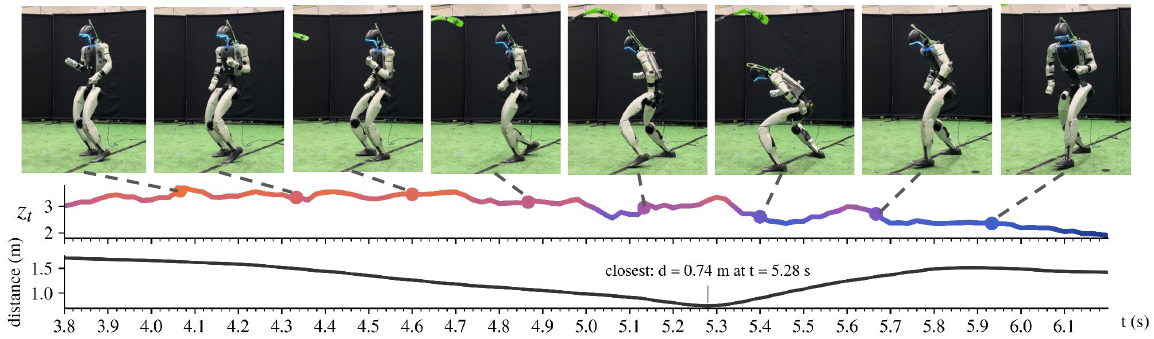} 
\par\vspace{3mm}
\includegraphics[width=\textwidth]{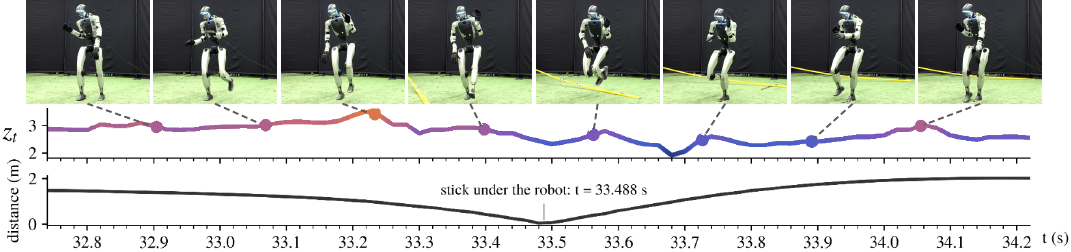}
\caption {\textbf{Real-world ball and ground stick dodging experiment.} Top: the humanoid crouches to dodge the hockey stick. Bottom: the humanoid jumps over the yellow pole. The budget $z_t$ is shown at the snapshot times, where a brighter color indicates more effort toward safety; $z_t$ rises as an obstacle approaches, allowing larger deviation from the reference motion to avoid collision. The ball-to-robot distance is the Euclidean distance from the ball to the torso with the closest distance 0.74 m; the stick-to-robot distance is measured in the $xy$-plane and reaches zero as the stick passes under the robot ($t=33.488$\,s).}
\label{fig:hardware-budget}
\end{figure*}
We fit both critics with $V^\ell_\psi$ and $V^h_\psi$ parameterized by $\psi$, which are updated using the GAE-style objective~\cite{schulman2015high} with the rollout of the world model $f_\omega$. 
For a rollout of length $T$, the estimated cost and safety returns are
\begin{equation}
\label{eq:rollout-returns}
\begin{aligned}
    \hat J &=  \sum_{t=0}^{T-1}\gamma^t\ell_t
        + \gamma^T V^\ell_\psi(\hat x_T,z_T), \\
    \hat H &=  \max\left\{
        \max_{0\leq t<T} h(\hat x_t),~
        V^h_\psi(\hat x_T,z_T)\right\}.
\end{aligned}
\end{equation}
The resulting optimization for the inner problem is
\begin{equation}
\label{eq:actor-loss}
    \min_\theta\ \max\{\hat H,~\hat J-z_0\}.
\end{equation}
BPTT then differentiates this objective through the imagined trajectory rollouts to update the policy $\pi_\theta$:
\begin{equation}
\label{eq:bptt}
    \frac{d\hat x_{t+1}}{d\theta}
    =\frac{\partial f_\omega}{\partial x}
        \frac{d\hat x_t}{d\theta}
    +\frac{\partial f_\omega}{\partial u}
        \frac{du_t}{d\theta},\qquad
    \frac{d\hat x_0}{d\theta}=0.
\end{equation}
 During the actor update on $\pi_\theta$, the world model $f_\omega$ and critic $V^\ell_\psi$ and $V^h_\psi$ remain fixed. 
The maximum in~\eqref{eq:actor-loss} selects the active safety or cost branch. 


\subsubsection{Budget Update}
With the learned policy and critics fixed, we define the value function in the epigraph form
\begin{equation}
\label{eq:learned-score}
    \tilde V_\psi(x,z)=\max\{V^h_\psi(x,z),~
        V^\ell_\psi(x,z)-z\}.
\end{equation}

The outer problem uses privileged state information during training to select the smallest predicted feasible budget as a teacher target by solving
\begin{equation}
\label{eq:epigraph-control}
    \begin{aligned}
z^\star(x) = \arg \min\ &z \\ 
        \mathrm{s.t.}\quad &\tilde V_\psi(x,z)\leq 0, \\
                                    & 0 \le z \le z_{\max}.
    \end{aligned}
\end{equation}
By~\Cref{rmk:inf-z}, for infeasible $x_0$, $V^h(x_0, z)$ will stay positive. In this case, we return $z_{\max}$ to indicate that $x_0$ is not possible to be safe under the limited budget. When $z^\star(x) < z_{\max}$, we have the optimal policy $\pi_\theta(o, z^\star(x))$. 

In our policy conditioned on the partial observation $o_t$,
we distill $z^\star(x)$ into a budget network $z_\phi(o_t)\in[0,z_{\max}]$.
At deployment, the controller computes the budget using $o_t$ first and then gives it to the policy:
\begin{equation}
\label{eq:distilled-budget}
    z_t=z_\phi(o_t),\qquad
    u_t=\pi_\theta(o_t,z_t).
\end{equation}


\subsubsection{Candidate Safety Certificate}
\label{sec:selection}
For $x \in \mathcal{X}$ and the optimal budget $z^\star(x) < z_{\max}$, we have the candidate safe set as:
\begin{equation}
\label{eq:candidate}
    \begin{aligned}
        {\C}_\psi=\{x\in\X:\ &~ \tilde{V}_\psi\bigl(x,z^\star(x)\bigr)\leq 0\}.
    \end{aligned}
\end{equation}
By the definition of $\tilde V_\psi$, $V^h_\psi \le 0$ for feasible states under the learned policy $\pi_\theta$ and thus $\C_\psi \subseteq \mathcal{S}$.
\begin{remark}
\label{rmk:certificate}
    Ideally, policy $\pi_\theta$ ensures $h(x_t) \le 0$ for all $x_t \in \C_\psi$. 
    Due to the approximation error of critic training, $\C_\psi$ may misclassify safety. The imperfection of the policy training may also make a state in $\C_\psi$ unsafe.  
\end{remark}

\section{Experiments}
In this section we will answer the following questions:
\begin{enumerate}
    \item Can the learned policy be deployed on physical robots to achieve both motion tracking and safety? 
    \item How does the proposed method compare with the existing safety-critical learning methods? 
    \item Does the learned safe set $\C_\psi$ certify safety? 
\end{enumerate}
\label{sec:experiments}
We use the Unitree G1 humanoid robot as our testbed. We over-approximate each robot link with spheres for collision detection~\eqref{eq:obstacle-constraint}. We consider two settings: a sphere moving through the air, referred to as \emph{Ball}, and a stick sweeping along the ground, referred to as \emph{Ground Stick}.


\begin{table*}[t]
  \centering
  \caption{Comparison with baselines on Ball dodging (left) and Ground Stick dodging (right).}
  \label{tab:baselines}
  \setlength{\tabcolsep}{4.5pt}
  \begin{tabular*}{\textwidth}{@{\extracolsep{\fill}}lcccccccc}
    \toprule
    & \multicolumn{4}{c}{Ball} & \multicolumn{4}{c}{Ground stick} \\
    \cmidrule(lr){2-5}\cmidrule(lr){6-9}
    Method & $E_\text{body}$ (cm)\,$\downarrow$ & $E_\text{root}$ (m)\,$\downarrow$ & Reward\,$\uparrow$ & Dodge (\%)\,$\uparrow$
           & $E_\text{body}$ (cm)\,$\downarrow$ & $E_\text{root}$ (m)\,$\downarrow$ & Reward\,$\uparrow$ & Dodge (\%)\,$\uparrow$ \\
    \midrule
    \multicolumn{9}{l}{\textit{Multi-motion: one policy for all 40 LAFAN1 motions}} \\
    SuperSafe (ours) & \textbf{4.66} & 2.59 & \textbf{0.0774} & \textbf{88.8} & \textbf{4.76} & 1.73 & 0.0771 & \textbf{90.6} \\
    ResSafe          & 5.64 & \textbf{2.09} & 0.0746 & 37.0 & \textbf{4.76} & \textbf{1.03} & \textbf{0.0788} & 4.2 \\
    \midrule
    \multicolumn{9}{l}{\textit{Single-motion: mean over five clips of LAFAN1 motions}} \\
    SuperSafe (ours)$^\dagger$ & \textbf{4.44} & \textbf{2.49} & \textbf{0.0777} & \textbf{90.8} & \textbf{4.47} & 1.50 & \textbf{0.0779} & \textbf{93.5} \\
    EFPPO   & 5.24 & 8.23 & 0.0713 & 47.7 & 4.54 & \textbf{1.42} & \textbf{0.0779} & 4.9 \\
    RCRL    & 6.36 & 6.28 & 0.0653 & 49.7 & 5.38 & 1.99 & 0.0716 & 31.0 \\
    PAC-MAN & 5.45 & 7.68 & 0.0703 & 58.0 & \textbf{4.47} & 2.72 & 0.0769 & 8.2 \\
    \bottomrule
  \end{tabular*}
\begin{minipage}{\textwidth}
\vspace{3pt}

Multi-motion: one policy trained on all 40 LAFAN1 motions. Single-motion: EFPPO, RCRL, and PAC-MAN are trained and evaluated separately on five clips of dance, walk, fight, jumps, and run; values are means over the clips.
None of the policies observes its global position, so $E_\text{root}$ accumulates over time without reset. 
$^\dagger$The multi-motion policy, evaluated on the same clips.

\end{minipage}

\end{table*}

\begin{table}[t]
  \centering
  \caption{Candidate safe set verification by collision rates }
  \label{tab:confusion}
  \begin{tabular*}{\columnwidth}{@{\extracolsep{\fill}}lcc@{}}
    \toprule
    Attack & $x_{\mathrm{start}} \in \mathcal{C}_\psi$ & $x_{\mathrm{start}}  \notin \mathcal{C}_\psi$ \\
    \midrule
    Ball         & 8.53\% &  59.44\% \\
    Ground Stick & 12.04\% & 60.16\% \\
    \bottomrule
  \end{tabular*}

  \vspace{6pt}
  \begin{minipage}{\columnwidth}
Results cover 18{,}312 ball attacks and 17{,}973 ground-stick attacks in 2{,}048 simulated environments, each run for 30\,s. Domain randomization introduces errors in the candidate safe set $\C_\psi$. Nevertheless, certified states exhibit a substantially lower collision rate. %
  \end{minipage}
\end{table}

\begin{table}[t]
  \centering
  \caption{The safe set $\mathcal{C}_\psi$ comparison for the Ball setting}
  \label{tab:cset-single}
  \setlength{\tabcolsep}{1.5pt}
  \begin{tabular*}{\columnwidth}{@{\extracolsep{\fill}}lcccccc@{}}
    \toprule
    & \multicolumn{3}{c}{\method (ours), \%} & \multicolumn{3}{c}{EFPPO, \%} \\
    \cmidrule(lr){2-4}\cmidrule(lr){5-7}
    Clip & Safe cov.\,$\uparrow$ & In $\mathcal{C}_\psi$ & Overall & Safe cov.\,$\uparrow$ & In $\mathcal{C}_\psi$ & Overall \\
    \midrule
    Dance & 94.3 & 6.71 & 9.89 & 0.1 & 0.00 & 73.13 \\
    Walk & 98.5 & 5.90 & 7.51 & 18.6 & 1.19 & 32.34 \\
    Fight & 97.2 & 7.32 & 10.46 & 8.1 & 3.18 & 52.89 \\
    Jump & 97.8 & 5.43 & 7.62 & 22.4 & 2.84 & 41.86 \\
    Run & 98.3 & 5.35 & 7.15 & 42.7 & 4.32 & 36.21 \\
    \midrule
    All & \textbf{97.2} & 6.14 & \textbf{8.54} & 21.4 & 3.22 & 47.29 \\
    \bottomrule
  \end{tabular*}
  \par\vspace{6pt}
  \begin{minipage}{\columnwidth}
Safe cov.: the fraction of successfully dodged attacks that start in $\C_\psi$. In $\C_\psi$: the collision rate among certified attacks. Overall: the collision rate across all evaluated attacks. More extensive coverage and lower collision rate indicate better safe set quality. 
  \end{minipage}

\end{table}

\subsection{Training Setup}

The Unitree G1 has 29 degrees of freedom and is trained in mjlab~\cite{mjlab} with 4096 parallel environments for tracking 40 LAFAN1 clips~\cite{lafan1}. Safety constraints are defined as spheres attached to the tracked bodies as shown in Fig.~\ref{fig:corridors}. 
For the Ball setting, three foot spheres can be replaced by one ankle sphere for simplification. 
Each sphere $i$ contributes one constraint $h_i=\rho_b+\rho_o-d_i$, where $d_i$ is the distance from the sphere center to the obstacle.  
In the Ball setting, a ball of radius 0.10\,m attacks the humanoid at 1.5--4\,m/s, ranging 0.64\,m below and 0.5\,m above the pelvis, from the feet to the head.
In the Ground Stick setting, its axis is 3--8\,cm above the ground and sweeps through the robot from a random horizontal direction at 2--5\,m/s. The actor observes the obstacle as its last 10 marker positions in the robot frame. The initial budget is sampled uniformly $z_0\sim\mathcal{U}[0,5]$.

\subsection{Real-World Experiments}
\method tracks all 40 clips of LAFAN1 motions while avoiding collisions with a single policy. The policy transfers zero-shot from simulation to a real Unitree G1 robot. For the Ball setting, we use the marker attached to the head of a hockey stick to represent the ball. For the Ground Stick setting, we send positions of the two sets of markers on the stick to the robot to represent the entire stick. 
For obstacles attacking at different heights, the policy learns distinct dodging modes, including crouching, lifting its leg, leaning its waist away, and jumping, as shown in Fig.~\ref{fig:teaser}. 
In Fig.~\ref{fig:hardware-budget}, we report the evolution of budget $z_t$ and the distance between the obstacle and the humanoid in the Ball and Ground Stick settings. 
During the crouch and the jump, the learned budget rises before a potential collision. 
The policy then adjusts its behavior to prioritize safety over motion tracking.

\subsection{Comparison with Existing Learning Methods}

We compare \method with four baselines: EFPPO~\cite{so2023solving}, the epigraph-form constrained RL trained with PPO; RCRL~\cite{yu2022reachability}, which learns a critic for the safety constraint and enforces it through learned Lagrangian multipliers; PAC-MAN~\cite{yang2026pacman}, which guides RL training with a CBF-inspired reward; and ResSafe~\cite{qu2026ressafe}, which learns a residual safety policy on top of a frozen tracking policy. \method can be trained on all 40 LAFAN1 motions, while EFPPO, RCRL, and PAC-MAN tend to be difficult to scale to 40 motions. 
We therefore train them on five single clips of different motions and evaluate \method on the same clips. ResSafe scales to 40 motions; it reuses our tracking policy with $z \equiv 0$, which never activates the dodging behavior. 

We report the results in the Ball and Ground Stick setting in~\Cref{tab:baselines}.
We compare the body position error relative to the pelvis $E_\text{body}$, the global pelvis error $E_\text{root}$, the motion tracking reward~\eqref{eq:trk-reward}, and the dodge rate. All the errors and reward are averaged over the steps on 2048 parallel environments, with each method playing its motion clip from first to last frame.  

In the Ball setting, ResSafe maintains a low $E_\text{root}$ but dodges infrequently, while the other baselines achieve higher dodge rates at the cost of substantially larger $E_\text{root}$. This suggests that they often evade attacks by moving the whole body away from the obstacle. By contrast, \method achieves the strongest overall performance, with its high dodge rate and low $E_\text{root}$ suggesting that it tends to evade attacks through localized posture adjustments. In the Ground Stick simulation setting, a stick that is 20 meters long spans the humanoid’s path, so it must jump to avoid collision. All baselines retain good motion tracking performance but have very low dodge rates, suggesting that their policies do not reliably learn the required jumping maneuver.


To examine the role of the inner optimization in these results, we compare \method with EFPPO. Both methods use the epigraph formulation for stable training, but \method uses first-order gradients propagated through the learned world model when the safety branch in \eqref{eq:actor-loss} is active, whereas EFPPO uses zeroth-order optimization. \method achieves a dodge rate more than 1.5 times that of EFPPO in the Ball setting and 19 times that in the Ground Stick setting. These gains suggest that first-order gradients provide more informative guidance for learning effective evasive behaviors, although further ablations are needed to isolate their contribution. 



\subsection{Verification of the Safe Set}




We test if the candidate safe set $\C_\psi$ in~\eqref{eq:candidate} can certify safety. 
We simulate 2048 environments in mjlab for 30 s in each scenario; each environment samples its own domain randomization including foot friction, torso center of mass offset, and joint encoder bias, fixed for the rollout.
For every attack, we record whether the state at the attack start time lies in $\C_\psi$, i.e., $x_\text{start}\in\C_\psi$ and whether a collision, i.e., $h>0$, happens. The results are summarized in  Table~\ref{tab:confusion}.

For attacks with state $x_{\mathrm{start}} \in \C_\psi$, the observed collision rates are 8.53\% for Ball and 12.04\% for Ground Stick.
For attacks with $x_{\mathrm{start}} \notin \C_\psi$, the corresponding rates are 59.44\% and 60.16\%, approximately $7$ and $5$ times the rates for $x_{\mathrm{start}} \in \C_\psi$. Thus, states certified by $\mathcal{C}_\psi$ have a dramatically lower collision rate. Domain randomization introduces variations in the system dynamics that $\C_\psi$ cannot fully capture. Together with learning errors, this limitation makes $\C_\psi$ a promising but imperfect candidate safe set. To further improve the accuracy, we can finetune $\C_\psi$ and $z_\phi$ with the policy fixed.

We further compare the certificate of EFPPO and \method. Table~\ref{tab:cset-single} compares the candidate safe sets of \method and EFPPO across individual motions, both defined by \eqref{eq:candidate}. We report three metrics over attacks. Safe set coverage is the fraction of successfully dodged attacks that start in \(\C_\psi\). The collision rate within \(\C_\psi\) is the fraction of attacks starting in $\C_\psi$ that collide, while the overall policy collision rate is the fraction of all evaluated attacks that collide, regardless of certification. High coverage and a low collision rate within \(\C_\psi\) indicate a less conservative, reliable safe set; a low overall collision rate reflects policy safety. 

As shown in Table~\ref{tab:cset-single}, \method achieves substantially higher safe set coverage and a lower overall policy collision rate. Although EFPPO has a lower collision rate within $\C_\psi$, its much lower coverage indicates that its candidate safe set is more conservative and certifies fewer successful dodges. These results highlight that certificate-level reliability and policy-level safety are distinct: a low collision rate within $\C_\psi$ alone does not imply a safer policy when coverage is limited.

\section{Discussion} 
\textbf{Optimality.} As we show in the baseline comparison, \method achieves the highest dodging rate and tracking reward across all scenarios. Among the safety filter-based methods, ResSafe learns residual corrections on top of the tracking policy, but the action need not remain optimal. PAC-MAN incorporates CBF constraints into the reward, but finite penalty weights do not guarantee equivalence to the constrained problem. Among the constrained RL methods, RCRL achieves a lower reward than EFPPO. This finding is consistent with the analysis in~\cite{so2023solving}, which shows large multipliers can destabilize Lagrangian optimization and finite multiplier may not ensure the objective is equivalent to the converged problem. 

\textbf{First-order gradients.} Although EFPPO and \method solve equivalent constrained optimization problems, \method achieves a lower tracking error and a substantially higher dodging rate. We hypothesize that this difference arises because \method uses first-order gradients from the learned world models to optimize the epigraph-form objective. When the safety branch is active, its gradient directly guides the policy update. As discussed in~\citep{liao2026supermimic}, first-order gradients help achieve higher rewards in motion tracking. Since safety also enters our objective, we expect these gradients to help improve safety more efficiently as well.

\textbf{Safety certificate.} Though the learned safety certificate can classify the safe and unsafe sets, there are still errors. As we train and test the safe set with domain randomizations, the accuracy due to this stochasticity is unavoidable. How to characterize the uncertainty and relate it to possible sensor models remains an interesting future research direction. By~\Cref{rmk:certificate}, there are also approximation errors from neural networks. To further improve the accuracy, we can finetune the safety certificate learning with the policy fixed. 


\section{Conclusion}
We present the \method framework for safe whole-body humanoid control. We show that solving a constrained optimal control problem enables a single policy to achieve a substantially higher dodge rate while maintaining agile motion tracking. Future work will focus on improving the quality of the safety certificate to reduce the misclassifications and on a more comprehensive ablation study on the role of first-order gradients from the world model. 

\section*{Acknowledgement}
We would like to thank Yufeng Chi, Yiyang Shao, Frank Wang, Zihan Chen for their support during the experiment.


\balance
\bibliographystyle{plainnat}
\bibliography{bib/references}

@inproceedings{prajna2004nonlinear,
  author    = {Prajna, Stephen and Papachristodoulou, Antonis and Wu, Fen},
  title     = {Nonlinear Control Synthesis by Sum of Squares Optimization:
               A {Lyapunov}-Based Approach},
  booktitle = {5th Asian Control Conference},
  volume    = {1},
  pages     = {157--165},
  year      = {2004}
}

@article{lasserre2008nonlinear,
  author  = {Lasserre, Jean B. and Henrion, Didier and Prieur, Christophe
             and Tr{\'e}lat, Emmanuel},
  title   = {Nonlinear Optimal Control via Occupation Measures
             and {LMI}-Relaxations},
  journal = {SIAM Journal on Control and Optimization},
  volume  = {47},
  number  = {4},
  pages   = {1643--1666},
  year    = {2008},
  doi     = {10.1137/070685051}
}

@inproceedings{chang2019neural,
  author    = {Chang, Ya-Chien and Roohi, Nima and Gao, Sicun},
  title     = {Neural {Lyapunov} Control},
  booktitle = {Advances in Neural Information Processing Systems},
  volume    = {32},
  year      = {2019}
}

@inproceedings{robey2020learning,
  author    = {Robey, Alexander and Hu, Haimin and Lindemann, Lars
               and Zhang, Hanwen and Dimarogonas, Dimos V. and Tu, Stephen
               and Matni, Nikolai},
  title     = {Learning Control Barrier Functions from Expert Demonstrations},
  booktitle = {IEEE Conference on Decision and Control (CDC)},
  year      = {2020},
  url       = {https://arxiv.org/abs/2004.03315}
}

@inproceedings{dai2021lyapunov,
  author    = {Dai, Hongkai and Landry, Benoit and Yang, Lujie
               and Pavone, Marco and Tedrake, Russ},
  title     = {{Lyapunov}-Stable Neural-Network Control},
  booktitle = {Robotics: Science and Systems},
  year      = {2021},
  doi       = {10.15607/RSS.2021.XVII.063}
}

@inproceedings{yang2024lyapunov,
  author    = {Yang, Lujie and Dai, Hongkai and Shi, Zhouxing
               and Hsieh, Cho-Jui and Tedrake, Russ and Zhang, Huan},
  title     = {{Lyapunov}-Stable Neural Control for State and Output Feedback:
               A Novel Formulation},
  booktitle = {Proceedings of the 41st International Conference
               on Machine Learning},
  series    = {Proceedings of Machine Learning Research},
  volume    = {235},
  year      = {2024},
  url       = {https://proceedings.mlr.press/v235/yang24f.html}
}

@inproceedings{lin2024verification,
  author    = {Lin, Albert and Bansal, Somil},
  title     = {Verification of Neural Reachable Tubes via Scenario
               Optimization and Conformal Prediction},
  booktitle = {Proceedings of the 6th Annual Learning for Dynamics
               and Control Conference},
  series    = {Proceedings of Machine Learning Research},
  volume    = {242},
  pages     = {719--731},
  year      = {2024},
  url       = {https://proceedings.mlr.press/v242/lin24a.html}
}

@inproceedings{chanesane2024cat,
  author    = {Chane-Sane, Elliot and L{\'e}ziart, Pierre-Alexandre and
               Flayols, Thomas and Stasse, Olivier and Sou{\`e}res, Philippe
               and Mansard, Nicolas},
  title     = {{CaT}: Constraints as Terminations for Legged Locomotion
               Reinforcement Learning},
  booktitle = {IEEE/RSJ International Conference on Intelligent Robots
               and Systems (IROS)},
  pages     = {13303--13310},
  year      = {2024},
  doi       = {10.1109/IROS58592.2024.10802334}
}

@article{long2026safestop,
  author  = {Long, Junfeng and Abbeel, Pieter and Sreenath, Koushil and
             Horowitz, Roberto and Shi, Guanya and Liu, C. Karen},
  title   = {Humanoid Safe Stop via Learned Stoppability Value},
  journal = {arXiv preprint arXiv:2609.02358},
  year    = {2026},
  url     = {https://arxiv.org/abs/2609.02358}
}

@article{xue2026collisionfree,
  author  = {Xue, Han and Liang, Sikai and Zhang, Zhikai and Zeng, Zicheng
             and Liu, Yun and Lian, Yunrui and Wang, Jilong and Liu, Qingtao
             and Shi, Xuesong and Yi, Li},
  title   = {Collision-Free Humanoid Traversal in Cluttered Indoor Scenes},
  journal = {IEEE Robotics and Automation Letters},
  volume  = {11},
  number  = {8},
  pages   = {9183--9190},
  year    = {2026},
  url     = {https://arxiv.org/abs/2601.16035}
}

@article{li2026bare,
  author  = {Li, Zihao and Chen, Tong and Song, Hua and Ding, Zitong and
             Xu, Zihao and Hao, Ce and Bai, Weibang},
  title   = {{BARE}: Body-Aware Reflexive Evasion for Humanoid Robots},
  journal = {arXiv preprint arXiv:2611.32642},
  year    = {2026},
  url     = {https://arxiv.org/abs/2611.32642}
}

@article{chen2025gmt,
title={{GMT}: General Motion Tracking for Humanoid Whole-Body Control},
author={Chen, Zixuan and Ji, Mazeyu and Cheng, Xuxin and Peng, Xuanbin and Peng, Xue Bin and Wang, Xiaolong},
journal={arXiv:2506.14770},
year={2025}
}

@inproceedings{qi2026humanoidgpt,
  author    = {Qi, Zekun and Chen, Xuchuan and Wang, Jilong and Lin, Chenghuai and
               Lian, Yunrui and Zhang, Wenyao and Yu, Xinqiang and Wang, He and Yi, Li},
  title     = {Humanoid Generative Pre-Training for Zero-Shot Motion Tracking},
  booktitle = {Proceedings of the IEEE/CVF Conference on Computer Vision
               and Pattern Recognition (CVPR)},
  month     = {June},
  year      = {2026},
  pages     = {20834--20844}
}

@article{
sonic,
author = {Zhengyi Luo  and Ye Yuan  and Tingwu Wang  and Chenran Li  and Fernando Castañeda  and Sirui Chen  and Zi-Ang Cao  and Jiefeng Li  and David Minor  and Qingwei Ben  and Jinhyung Park  and David Sami  and Zi Wang  and Xingye Da  and Runyu Ding  and Cyrus Hogg  and Lina Song  and Edy Lim  and Eugene Jeong  and Tairan He  and Haoru Xue  and Wenli Xiao  and Simon Yuen  and Jan Kautz  and Yan Chang  and Umar Iqbal  and Linxi “Jim” Fan  and Yuke Zhu },
title = {{SONIC}: Supersizing motion tracking for natural humanoid whole-body control},
journal = {Science Robotics},
volume = {11},
number = {117},
pages = {eaed4592},
year = {2026},
doi = {10.1126/scirobotics.aed4592},
URL = {https://www.science.org/doi/abs/10.1126/scirobotics.aed4592},
eprint = {https://www.science.org/doi/pdf/10.1126/scirobotics.aed4592}}

@inproceedings{morton2026constrained,
    author = {Morton, Daniel and Mohnot, Pranit and Pavone, Marco},
    title = {Constrained Whole-Body Tracking for Humanoid Robots},
    booktitle = {Conference on Robot Learning},
    year = {2026}
}

@inproceedings{schulman2015high,
    author = {Schulman, John and Moritz, Philipp and Levine, Sergey and Jordan, Michael I. and Abbeel, Pieter},
    title = {High-Dimensional Continuous Control Using Generalized Advantage Estimation},
    booktitle = {International Conference on Learning Representations},
    year = {2016}
}

@article{peng2018deepmimic,
    author = {Peng, Xue Bin and Abbeel, Pieter and Levine, Sergey and van de Panne, Michiel},
    title = {{DeepMimic}: Example-Guided Deep Reinforcement Learning of Physics-Based Character Skills},
    journal = {ACM Transactions on Graphics},
    volume = {37},
    number = {4},
    pages = {143:1--143:14},
    year = {2018}
}

@misc{morton2026safetracking,
      title={Safety-Conditioned Motion Tracking for Humanoid Robots}, 
      author={Daniel Morton and Marco Pavone and Carmelo Sferrazza and Koushil Sreenath},
      year={2026},
      eprint={2612.03087},
      archivePrefix={arXiv},
      primaryClass={cs.RO},
      url={https://arxiv.org/abs/2612.03087}, 
}

@article{liao2026beyondmimic,
    author = {Liao, Qiayuan and Truong, Takara E. and Huang, Xiaoyu and Gao, Yuman and Tevet, Guy and Sreenath, Koushil and Liu, C. Karen},
    title = {{BeyondMimic}: From Motion Tracking to Versatile Humanoid Control via Guided Diffusion},
    journal = {Science Robotics},
    volume = {11},
    number = {117},
    pages = {eadx8924},
    year = {2026}
}

@inproceedings{liao2026supermimic,
    author = {Liao, Qiayuan and Shao, Yiyang and Long, Junfeng and Zakka, Kevin and Horowitz, Roberto and Abbeel, Pieter and Sreenath, Koushil},
    title = {{SuperMimic}: Scaling Humanoid Whole-Body Control with One Differentiable World Model},
    booktitle = {Conference on Robot Learning},
    year = {2026}
}

@inproceedings{so2023solving,
    author = {So, Oswin and Fan, Chuchu},
    title = {Solving Stabilize-Avoid via Epigraph Form Optimal Control using Deep Reinforcement Learning},
    booktitle = {Proceedings of Robotics: Science and Systems},
    year = {2023}
}

@article{hsu2024safetyfilter,
    author = {Hsu, Kai-Chieh and Hu, Haimin and Fisac, Jaime F.},
    title = {The Safety Filter: A Unified View of Safety-Critical Control in Autonomous Systems},
    journal = {Annual Review of Control, Robotics, and Autonomous Systems},
    volume = {7},
    pages = {47--72},
    year = {2024}
}

@article{fisac2019general,
    author = {Fisac, Jaime F. and Akametalu, Anayo K. and Zeilinger, Melanie N. and Kaynama, Shahab and Gillula, Jeremy and Tomlin, Claire J.},
    title = {A General Safety Framework for Learning-Based Control in Uncertain Robotic Systems},
    journal = {IEEE Transactions on Automatic Control},
    volume = {64},
    number = {7},
    pages = {2737--2752},
    year = {2019}
}

@inproceedings{bansal2021deepreach,
    author = {Bansal, Somil and Tomlin, Claire J.},
    title = {{DeepReach}: A Deep Learning Approach to High-Dimensional Reachability},
    booktitle = {IEEE International Conference on Robotics and Automation},
    pages = {1817--1824},
    year = {2021}
}

@inproceedings{yu2022reachability,
    author = {Yu, Dongjie and Ma, Haitong and Li, Shengbo and Chen, Jianyu},
    title = {Reachability Constrained Reinforcement Learning},
    booktitle = {Proceedings of the 39th International Conference on Machine Learning},
    series = {Proceedings of Machine Learning Research},
    volume = {162},
    pages = {25636--25655},
    year = {2022}
}

@inproceedings{nguyen2024gameplay,
    author = {Nguyen, Duy Phuong and Hsu, Kai-Chieh and Yu, Wenhao and Tan, Jie and Fisac, Jaime Fern{\'a}ndez},
    title = {{Gameplay Filters}: Robust Zero-Shot Safety through Adversarial Imagination},
    booktitle = {Proceedings of the 8th Conference on Robot Learning},
    volume = {270},
    series = {Proceedings of Machine Learning Research},
    pages = {387--407},
    year = {2025}
}

@inproceedings{qu2026ressafe,
    author = {Qu, Gechen and Zhang, Tong and Zhang, Bike and Wang, Yen-Jen and Sreenath, Koushil and Tomlin, Claire and Choi, Jason Jangho},
    title = {{ResSafe}: Learning Safety Filtering with Residual Reinforcement Learning for Humanoids},
    booktitle = {Conference on Robot Learning},
    year = {2026}
}

@book{boyd2004convex,
    author = {Boyd, Stephen and Vandenberghe, Lieven},
    title = {Convex Optimization},
    publisher = {Cambridge University Press},
    year = {2004}
}

@article{ames2017cbf,
    author = {Ames, Aaron D. and Xu, Xiangru and Grizzle, Jessy W. and Tabuada, Paulo},
    title = {Control Barrier Function Based Quadratic Programs for Safety Critical Systems},
    journal = {IEEE Transactions on Automatic Control},
    volume = {62},
    number = {8},
    pages = {3861--3876},
    year = {2017}
}

@inproceedings{bansal2017hj,
    author = {Bansal, Somil and Chen, Mo and Herbert, Sylvia and Tomlin, Claire J.},
    title = {{Hamilton--Jacobi} Reachability: A Brief Overview and Recent Advances},
    booktitle = {IEEE Conference on Decision and Control},
    year = {2017},
    pages = {2242--2253}
}

@inproceedings{choi2021cbvf,
    author = {Choi, Jason J. and Lee, Donggun and Sreenath, Koushil and Tomlin, Claire J. and Herbert, Sylvia L.},
    title = {Robust Control Barrier-Value Functions for Safety-Critical Control},
    booktitle = {IEEE Conference on Decision and Control},
    year = {2021},
    pages = {6814--6821}
}

@inproceedings{agrawal2017discrete,
    author = {Agrawal, Ayush and Sreenath, Koushil},
    title = {Discrete Control Barrier Functions for Safety-Critical Control of Discrete Systems with Application to Bipedal Robot Navigation},
    booktitle = {Proceedings of Robotics: Science and Systems},
    year = {2017}
}

@article{choi2022hybrid,
    author = {Choi, Jason J. and Agrawal, Ayush and Sreenath, Koushil and Tomlin, Claire J. and Bansal, Somil},
    title = {Computation of Regions of Attraction for Hybrid Limit Cycles Using Reachability: An Application to Walking Robots},
    journal = {IEEE Robotics and Automation Letters},
    year = {2022},
    volume = {7},
    number = {2},
    pages = {4504--4511}
}

@inproceedings{he2024agile,
    author = {He, Tairan and Zhang, Chong and Xiao, Wenli and He, Guanqi and Liu, Changliu and Shi, Guanya},
    title = {{Agile But Safe}: Learning Collision-Free High-Speed Legged Locomotion},
    booktitle = {Proceedings of Robotics: Science and Systems},
    year = {2024}
}

@inproceedings{yang2026cbfrl,
    author = {Yang, Lizhi and Werner, Blake and {de Sa}, Massimiliano and Ames, Aaron D.},
    title = {{CBF-RL}: Safety Filtering Reinforcement Learning in Training with Control Barrier Functions},
    booktitle = {IEEE International Conference on Robotics and Automation},
    year = {2026},
    pages = {17825--17832}
}

@article{majumdar2014occupation,
    author = {Majumdar, Anirudha and Vasudevan, Ram and Tobenkin, Mark M. and Tedrake, Russ},
    title = {Convex Optimization of Nonlinear Feedback Controllers via Occupation Measures},
    journal = {The International Journal of Robotics Research},
    volume = {33},
    number = {9},
    pages = {1209--1230},
    year = {2014}
}

@inproceedings{dawson2022robust,
    author = {Dawson, Charles and Qin, Zengyi and Gao, Sicun and Fan, Chuchu},
    title = {Safe Nonlinear Control Using Robust Neural {Lyapunov}-Barrier Functions},
    booktitle = {Proceedings of the 5th Conference on Robot Learning},
    volume = {164},
    series = {Proceedings of Machine Learning Research},
    pages = {1724--1735},
    year = {2022}
}

@inproceedings{sun2021contraction,
    author = {Sun, Dawei and Jha, Susmit and Fan, Chuchu},
    title = {Learning Certified Control Using Contraction Metric},
    booktitle = {Proceedings of the 2020 Conference on Robot Learning},
    volume = {155},
    series = {Proceedings of Machine Learning Research},
    pages = {1519--1539},
    year = {2021}
}

@article{schulman2017proximal,
    author = {Schulman, John and Wolski, Filip and Dhariwal, Prafulla and Radford, Alec and Klimov, Oleg},
    title = {Proximal Policy Optimization Algorithms},
    journal = {arXiv preprint arXiv:1707.06347},
    year = {2017}
}

@article{yang2026pacman,
    author = {Yang, Lizhi and Li, Junheng and Ames, Aaron D.},
    title = {{PAC-MAN}: Perception-Aware {CBF-RL} for Whole-Body Safety in Humanoid Dodgeball},
    journal = {arXiv preprint arXiv:2607.28623},
    year = {2026}
}

@inproceedings{stooke2020responsive,
    author = {Stooke, Adam and Achiam, Joshua and Abbeel, Pieter},
    title = {Responsive Safety in Reinforcement Learning by {PID} {Lagrangian} Methods},
    booktitle = {Proceedings of the 37th International Conference on Machine Learning},
    volume = {119},
    series = {Proceedings of Machine Learning Research},
    pages = {9133--9143},
    year = {2020}
}

@article{mjlab,
  title={mjlab: A Lightweight Framework for {GPU}-Accelerated Robot Learning},
  author={Zakka, Kevin and Liao, Qiayuan and Yi, Brent and Le Lay, Louis and Sreenath, Koushil and Abbeel, Pieter},
  journal={arXiv preprint arXiv:2601.22074},
  year={2026}
}

@article{lafan1,
  title={Robust Motion In-betweening},
  author={Harvey, F{\'e}lix G. and Yurick, Mike and Nowrouzezahrai, Derek and Pal, Christopher},
  journal={ACM Transactions on Graphics},
  volume={39},
  number={4},
  pages={60:1--60:12},
  year={2020}
}

\end{document}